\documentclass[conference]{IEEEtran}
\usepackage[T1]{fontenc}
\usepackage{times}
\usepackage[numbers]{natbib}
\usepackage{amsmath,amssymb}
\usepackage{booktabs}
\usepackage{graphicx}
\usepackage[bookmarks=true,hidelinks]{hyperref}
\hypersetup{pdftitle={Action Error Is Not Consequence: Closed-Loop Memory Allocation for Vision-Language-Action Policies},
  pdfauthor={Chongyi Wang, Jianing Liang, Jiacheng Qv, Jiarui Zhu, Xiaoting Ye, Hengyang Zhou, Jianshan Yang, Yipeng Yu, Jian Huang}}
\begin{document}
\title{Action Error Is Not Consequence:\\Closed-Loop Memory Allocation for Vision-Language-Action Policies}
\author{
\IEEEauthorblockN{Chongyi Wang$^{1,*}$\quad Jianing Liang$^{2,*}$\quad Jiacheng Qv$^{2}$\quad Jiarui Zhu$^{3}$\quad Xiaoting Ye$^{4}$\\[.3ex]
Hengyang Zhou$^{5}$\quad Jianshan Yang$^{6,7}$\quad Yipeng Yu$^{8,\dagger}$\quad Jian Huang$^{1,\dagger,\ddagger}$}
\IEEEauthorblockA{\begin{minipage}{0.99\textwidth}\centering\normalfont\small
$^{1}$Shanghai University\qquad $^{2}$Fudan University\\
$^{3}$Guangzhou Institutes of Biomedicine and Health, Chinese Academy of Sciences\\
$^{4}$Sanda University\qquad $^{5}$Nanjing University\\
$^{6}$School of Mechanical Engineering, Zhejiang University of Water Resources and Electric Power, Hangzhou 310018, China\\
$^{7}$Zhejiang Engineering Research Center of Advanced Water Conservancy Equipment,\\
Zhejiang University of Water Resources and Electric Power, Hangzhou 310018, China\\
$^{8}$Taobao \& Tmall Group of Alibaba\\[.45ex]
$^{*}$Equal contribution.\qquad $^{\dagger}$Joint supervision.\qquad $^{\ddagger}$Primary corresponding author.\\[.25ex]
J. Yang (\href{mailto:yangjsh@zuwe.edu.cn}{yangjsh@zuwe.edu.cn})\quad
Y. Yu (\href{mailto:yypzju@163.com}{yypzju@163.com})\quad
J. Huang (\href{mailto:huangj@shu.edu.cn}{huangj@shu.edu.cn})
\end{minipage}}}
\maketitle
\pagestyle{plain}\thispagestyle{plain}

\begin{abstract}
Which details should a robot remember most precisely? Minimizing action error can lead a vision-language-action policy to preserve the wrong information. On RoboMME's RouteStick task, the public LTM-$\pi$ policy completed 53 of 128 episodes with one compressed memory and 17 with another. The more successful memory had higher mean action error but lower error when the robot chose its next target at each segment start. We derive closed-loop reverse water-filling by comparing the deviation that survives feedback with the physical margin available at the critical moment. The rule weights squared cue error by $(GJ/\tau)^2$, combining action sensitivity $J$, closed-loop gain $G$ and effective tolerance $\tau$. When $G/\tau$ is constant, the rule recovers action-consistent allocation. With two bytes of memory in a simulated cabinet, favoring route over wrist precision raised contact-free placement by 52.1 percentage points with narrow rails but lowered it by 10.4 points with wider rails and a larger pin. Calibration predicted the highest-scoring split on each fixture before evaluation, while action error favored the wrist on both. When we weighted both codebook learning and encoding by consequence, the ranking also reversed for numerical cues and, on 16 new layouts, for cues read from video. The resulting design rule is to give the next bit to the cue whose error consumes the largest share of the available margin after feedback.
\end{abstract}

\begin{figure*}[t]
\centering
\includegraphics[trim=0bp 13bp 0bp 21bp,clip,width=.95\textwidth]{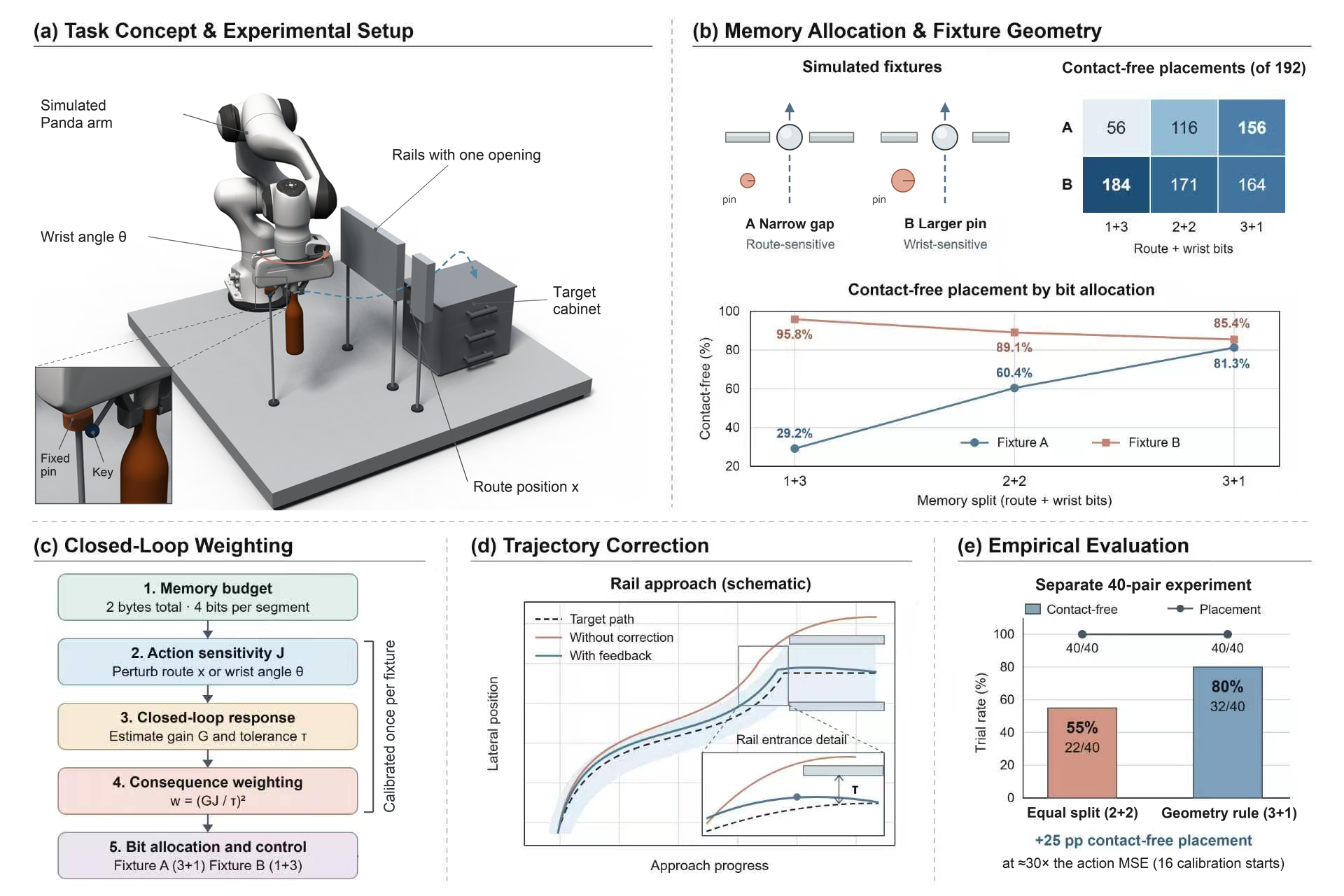}
\caption{\textbf{Fixture geometry reverses the best bit split.} (a) A wrist-mounted key clears a pin before the bottle passes through the gap to the cabinet top. (b,c) Calibration picks the top split on each fixture. Action error picks $1{+}3$ on both. (d) Schematic correction. (e) A separate 40-pair test compares a geometry rule with equal bits.}
\label{fig:concept}
\end{figure*}
\section{Introduction}
\label{sec:intro}

A robot has two bytes to remember four demonstrated paths for placing a bottle on top of a cabinet. For each path, it can spend three bits on where to cross a gap and one on how far to turn the wrist past a pin, or reverse that split. In simulation, prioritizing the crossing position gave 100 more contact-free placements in 192 trials with narrow rails. Widening the gap and enlarging the pin turned that gain into a loss of 20 placements (Fig.~\ref{fig:concept}a,b). For each encoding, the robot issued identical commands across fixtures until first contact.

This reversal poses a problem for compressors that decide what to keep by measuring changes in predicted actions. NativeMEM uses a vision-language-action (VLA) policy's action loss to compress each camera frame into one token~\cite{nativemem}, and VLA-ACL prunes visual tokens to preserve predicted actions~\cite{vlaacl}. In the cabinet, the same standardized perturbation changes the commands more for the wrist than for the crossing position. Action error therefore favors the wrist on both fixtures, even when the rails leave almost no room for a lateral error.

When an error occurs also matters. On RoboMME's RouteStick task~\cite{robomme}, LTM-$\pi$~\cite{ltm} completed 53/128 episodes with 175 renumbered slots and 17/128 with 16 slots at their original indices. Although the more successful memory had higher mean error (9.85 versus 7.84\,mm), it was more accurate when the robot chose its next target at segment starts (25.4 versus 31.1\,mm, Fig.~\ref{fig:route_rank}).

To isolate which cue matters, we weakened either route or wrist information while matching the total squared change in normalized commands over a rollout. Across three learned policies, weakening the wrist cue preserved every placement, whereas weakening the route cue reduced placement rates by 39--45 percentage points. In a separate two-byte test, shifting one bit per segment from wrist to route raised normalized mean squared action error nearly thirtyfold at matched calibration states, yet cut total rail contact from 1.56 to 0.23\,s in 40 paired trials (Fig.~\ref{fig:concept}e).

Our hypothesis is that \emph{the cost of forgetting a cue depends on how much of the available margin its error consumes at the critical moment}. Feedback can steer the bottle back toward its intended path, and a wide gap can absorb the remaining deviation. We use action sensitivity $J$ and closed-loop gain $G$ to predict that deviation, then divide by the effective tolerance $\tau$ along the robot's path to put millimeters and radians on a common scale (Fig.~\ref{fig:concept}c,d).

\noindent\textbf{Contributions.}
\begin{enumerate}
\item \textbf{Allocation.} We derive closed-loop reverse water-filling with weights $(GJ/\tau)^2$ on squared cue errors. Constant $G/\tau$ recovers action-consistent allocation (Sec.~\ref{sec:theory}).
\item \textbf{Timing and clearance.} On RouteStick, scoring segment starts improved ranking accuracy for deletion versus reindexing by 36.6 percentage points. In the cabinet, switching from teacher to policy trajectories for clearance calibration cut mean absolute error in predicted route failure rates from 36.38 to 3.79 points (Secs.~\ref{sec:public} and~\ref{sec:mechanism}).
\item \textbf{From bits to codebooks.} Calibration predicted the best observed split on both fixtures. Changing the fixture shifted the advantage of route precision by 62.5 percentage points for bit splits, 41.7 for learned numerical codebooks and 12.8 for codebooks fitted to video-derived cues (Sec.~\ref{sec:allocation}).
\end{enumerate}

\section{Related Work}
\label{sec:related}

\subsection{Memory for Vision-Language-Action Policies}
RoboMME tests spatial, temporal, object and procedural memory in manipulation~\cite{robomme}. MIKASA-Robo-VLA includes tasks that hide a cue before the robot needs it and reactive controls that keep it visible~\cite{mikasa}. Policies can retain keyframes~\cite{memer,momentmem}, compress each frame into a token~\cite{nativemem} or store latent transitions between observations~\cite{ltm}. Inferring how the policy uses these records is harder. On RoboMME counting tasks, changing time stamps alone can make a policy stop early~\cite{clockvla}. Swapping histories at the same current observation can change the robot's action without reliably directing it to the correct target~\cite{cma}. On RouteStick, we vary which transitions the released LTM-$\pi$ policy retains and how it indexes them. Scoring the same predictions at the moment of target selection can reverse the ranking of two memories.

\subsection{Action Consistency and Closed-Loop Evaluation}
VLA-ACL selects visual tokens to preserve the actions predicted from the full input~\cite{vlaacl}. APS-VLA adds prediction of future visual features~\cite{apsvla}. For demonstration memory, JEDI trains compressed representations to predict the next keyframe of a query episode and reports better demonstration following than action supervision alone~\cite{jedi}.

Compression criteria differ in \emph{where they measure error}. Action-JND estimates how far a token can change while the predicted action stays within tolerance~\cite{actionjnd}. Over a sequence of actions, CarryQ lets later tokens compensate for earlier rounding errors~\cite{carryq}. EASE uses the robot's operational-space inertia to weight motion discrepancies over an action chunk and assign precision to model layers~\cite{ease}. PRISM infers precision demand from demonstrated motion and gripper state to reweight flow-matching supervision~\cite{prism}. Changing the fixture can turn a contact-free placement into a pin collision even when the stored memory and every command before contact are identical.

Closed-loop tests reveal failures that action scores can miss~\cite{gateprov}. PruneCheck evaluates candidate pruning masks in paired trials from identical starts~\cite{prunecheck}. Because two successful runs can differ in how narrowly they clear an obstacle, we perturb individual cues and measure the deviation remaining at the constraint. For a fixed fixture and controller these measurements let us score new bit splits without further rollouts.

\subsection{Task-Aware Coding and Feedback Control}
Functional quantization allocates bits according to the sensitivity of a downstream computation~\cite{misra}. Task-based quantizers optimize the accuracy of a specified estimate~\cite{taskquant}, and rate--cost theory relates communication rate to the cost of feedback control~\cite{kostina}. In robot navigation, Pedram et al.~\cite{pedram} use reverse water-filling~\cite{cover} to allocate finer map resolution near a planned path. In our setting, the encoder knows the fixture but must commit its bits before it learns which demonstration segment the robot will execute. We estimate how much of the available clearance a cue error consumes after feedback. The resulting weight on squared cue errors is $(GJ/\tau)^2$. When learning a codebook, the action error already reflects the cue sensitivity $J$, so the same principle gives a weight of $(G/\tau)^2$ on squared action errors (Sec.~\ref{sec:theory}).

\section{Closed-Loop Reverse Water-Filling}
\label{sec:theory}

Moving one bit from wrist angle to crossing position can keep the bottle clear of the rails at the cost of a collision with the pin. We compare these risks by measuring how much of each physical margin a memory error consumes after feedback.

\subsection{From a stored error to a physical consequence}
When the robot stores a demonstration, it knows the fixture but has yet to learn which segment it will execute. Let $i=(k,t)$ index cue $k$ in demonstration segment $t$. We encode the cue once, even if the policy queries it several times. An encoding $m$ introduces an error $\varepsilon_i$ with mean square $D_i(m)=\mathbb E[\varepsilon_i^2]$.

When we perturb one cue at matched states, the change in a window of normalized commands has norm $\|\Delta a_i\|_2\simeq J_i|\varepsilon_i|$, where $J_i$ is the action sensitivity. After the controller responds, the physical deviation remaining at the critical moment has magnitude $|\Delta x_i|\simeq G_i\|\Delta a_i\|_2$. The closed-loop gain $G_i$ measures, for example, millimeters of lateral displacement at the rails per unit of command change. A controller that sees the crossing point can steer back before reaching the rails, reducing this gain.

We define the effective tolerance $\tau_i>0$ as the available margin in the same coordinate as $\Delta x_i$. A path close to one rail leaves less room for error toward that rail, even at a fixed gap width. Under a separable local approximation and equally likely requests, we compare total action error $A$ with a consequence score $C$,
\begin{align}
 A(m)&=\sum_i e_i(m), & e_i(m)&=J_i^2D_i(m), \label{eq:action}\\
 C(m)&=\sum_i r_i e_i(m), & r_i&=(G_i/\tau_i)^2. \label{eq:consequence}
\end{align}
Each term in $C$ estimates $\mathbb E[(\Delta x_i/\tau_i)^2]$, the mean squared displacement relative to the available margin. For a centered Gaussian error, linear response and symmetric limits, the probability of crossing either limit is
\begin{equation}
 P_i=\Pr(|\Delta x_i|>\tau_i)
     =2Q\!\left(1/\sqrt{r_i e_i}\right),
 \label{eq:fail}
\end{equation}
where $Q$ is the standard normal upper tail and $P_i=0$ when $r_i e_i=0$. We optimize the quadratic score $C$ and estimate passage probabilities separately, retaining the error direction for asymmetric constraints.

\begin{figure*}[t]
\centering
\includegraphics[trim=0bp 14bp 0bp 25bp,clip,width=.95\textwidth]{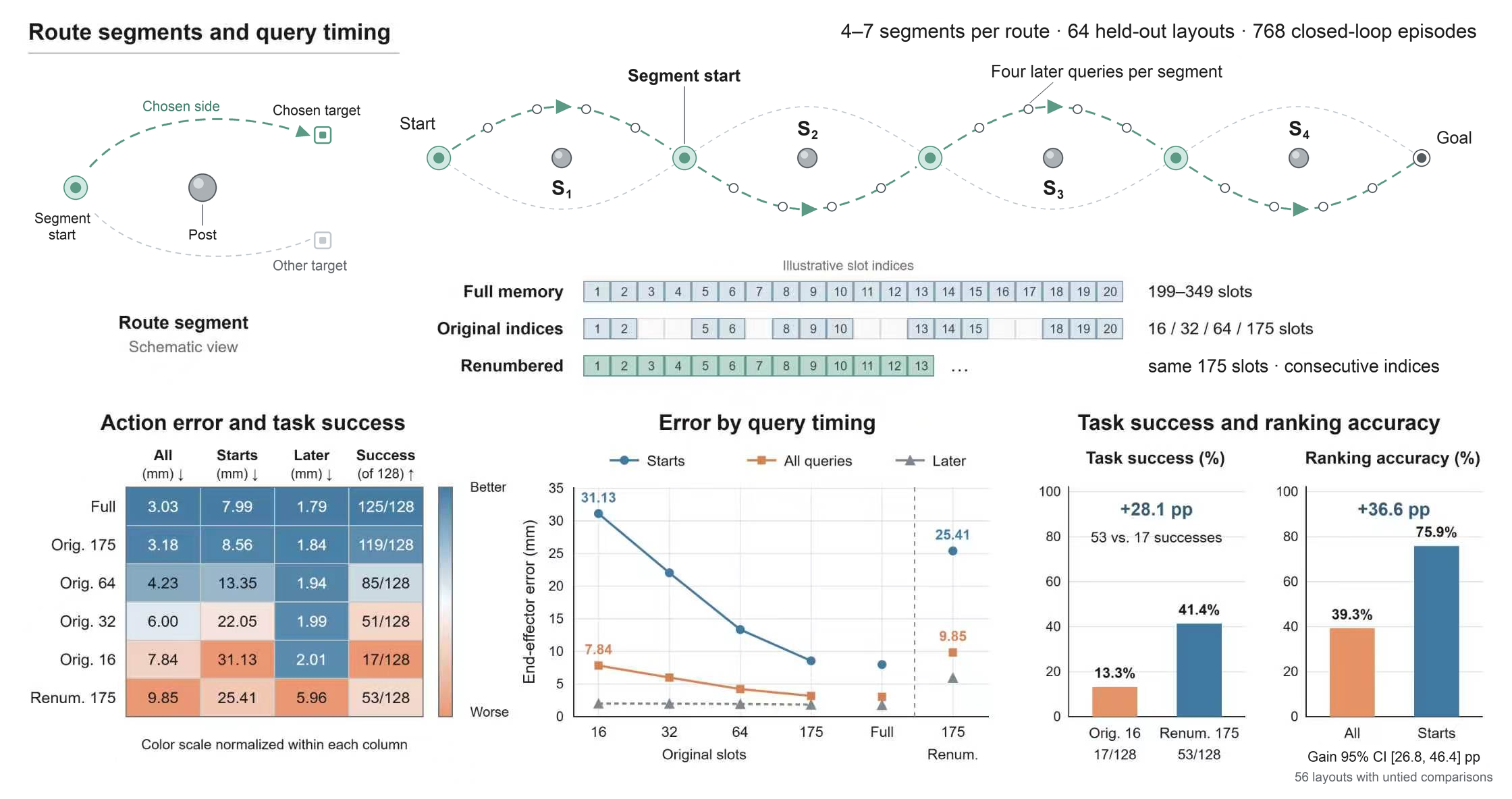}
\caption{\textbf{Segment starts improve ranking on RouteStick.} Renumbering keeps the same 175 slots. We derive later-query errors from the overall and start means (Supplement, Sec.~G). A ranking is correct when lower error predicts more completed segments. We average untied comparisons within layouts before averaging across layouts.}
\label{fig:route_rank}
\end{figure*}

\subsection{When action error reverses a ranking}
If $G_i/\tau_i$ is a positive constant, the scores rank every pair of memories identically. With unequal weights, a reversal still requires a trade-off. Reducing error on every cue cannot raise either score. Suppose instead that a new encoding adds $u>0$ to $e_1$ and subtracts $v>0$ from $e_2$, leaving all other terms fixed. Then $\Delta A=u-v$ and $\Delta C=r_1u-r_2v$. For $r_1>r_2>0$, action error falls while consequence rises \emph{if and only if}
\begin{equation}
 1<\frac{v}{u}<\frac{r_1}{r_2}.
 \label{eq:reversal}
\end{equation}
If feedback fully cancels the second error ($r_2=0<r_1$), any $v>u$ suffices. A fixture change can move $r_1/r_2$ across $v/u$ while leaving both action errors unchanged. The same trade-off can arise across time when a memory reduces error at the start of a movement but increases it later.

\subsection{Allocating the next bit}
We relax bit counts to real values and model distortion as $D_i=\sigma_i^2 2^{-2b_i}$, where $\sigma_i$ is the cue scale and $b_i$ its bit allocation. Minimizing $C$ over $b_i\geq 0$ with $\sum_i b_i\leq B$ gives reverse water-filling~\cite{cover} with closed-loop weights
\begin{equation}
 b_i^*=\left[\tfrac12\log_2\frac{w_i\sigma_i^2}{\theta}\right]_+,
 \qquad w_i=\left(\frac{G_iJ_i}{\tau_i}\right)^2 .
 \label{eq:cwf}
\end{equation}
Here $[x]_+=\max(x,0)$ and zero-weight cues receive zero bits. The marginal reduction in $C$ per bit is $2\ln(2)\,w_iD_i$. Equating it across active cues sets their $w_iD_i$ to a common level $\theta$ chosen to exhaust the budget. Cues with $w_i\sigma_i^2\leq\theta$ need no bits to meet that level. Lowering the largest term further would require more bits on every active cue, so the same allocation minimizes the largest crossing probability in Eq.~\eqref{eq:fail}. For two active cues of equal scale and sensitivity, the cue with twice the $G/\tau$ earns one more bit.

\subsection{Calibrating the decision before execution}
\label{sec:estimator}
To apply this rule in the cabinet, we pool the four demonstration segments by cue and estimate $g_k\simeq G_kJ_k\sigma_k$ directly. We compute $\sigma_k$ as the standard deviation of training magnitudes after centering separately by sign. We shift the requested segment's stored cue by $\alpha\sigma_k$, with $\alpha\in\{\pm 1/4,\pm 1/2\}$, skipping offsets that change the sign or exceed the encoding range. In the fixture comparison, we pair each perturbed run with a clean run from the same start. We measure their difference in lateral position or wrist angle one simulation substep before the first crossing or contact in either run. We fit $|\Delta x_k|$ against $|\alpha|$ through the origin within each layout and average the slopes equally across layouts.

We estimate $\tau_k$ in two ways. In exact replay, we interpolate the success rate against median measured displacement to find where contact-free placement with the requested directions falls to 90\%. On the executor's own uncompressed trajectories, we measure the displacement needed to cause first contact and take the seventh smallest of 64 margins, the empirical tenth percentile. Both methods measure each direction separately and use the tighter side for allocation.

We choose one integer split for all four segments by minimizing
\begin{equation}
 \widehat C(b)=\sum_k(\hat g_k/\hat\tau_k)^2\,2^{-2b_k}.
 \label{eq:split}
\end{equation}
A two-byte budget gives each segment four bits. Each cue uses one sign bit. Coding its magnitude with $b_k-1$ bits multiplies every cost by four, which leaves the choice unchanged. Let $R=(\hat g_{\rm route}/\hat\tau_{\rm route})/(\hat g_{\rm wrist}/\hat\tau_{\rm wrist})$. Before running any candidate, we compare the three costs in Eq.~\eqref{eq:split} to obtain
\begin{equation}
 (b_{\rm route},b_{\rm wrist})=
 \begin{cases}
 (3,1) & R>2,\\
 (2,2) & 1/2\leq R\leq 2,\\
 (1,3) & R<1/2 .
 \end{cases}
 \label{eq:fourbits}
\end{equation}
We break ties in favor of equal bits. On eight calibration layouts, each fitted slope changed by less than 0.1\% between fixtures. Widening the gap and enlarging the pin increased the executor's route margin from 0.83 to 14.33\,mm and reduced its wrist margin from 0.168 to 0.049\,rad. This moved $R$ from 20.33 to 0.344, switching the prediction from $3{+}1$ to $1{+}3$.

With fixed numbers of starts and perturbations per cue, the rollout count grows linearly with the number of cues. For the same fixture and executor we can score additional splits without further rollouts. To forecast success separately, we propagate each split's signed quantization errors as $\hat g_k\varepsilon_k/\sigma_k$ and consult the directional clearance distributions or replay curves (Sec.~\ref{sec:allocation}).

\subsection{From bit allocation to codebook learning}
A learned codebook can trade route precision for wrist precision without assigning bits to individual magnitudes. Even equal action weights penalize a one-standard-deviation error in proportion to $J_i^2\sigma_i^2$. In our video calibration, a quarter-standard-deviation shift in wrist angle produced 5.17 times the mean $\|\Delta a\|_2$ of the same standardized shift in crossing position. Since the squared action difference already contains $J_i^2$, we weight it by $r_i$ alone, giving
\begin{equation}
 \mathcal L_w=\mathbb E\!\left[\sum_i
 \left(\frac{\widehat G_i}{\widehat\tau_i}\right)^2
 \|\Delta a_i\|_2^2\right].
 \label{eq:lw}
\end{equation}
To estimate $G_i$, we regress absolute physical deviation on $\|\Delta a_i\|_2$ through the origin, pooling segments by cue. We compare commands at matched states over 64 steps for two route components and 68 steps for wrist rotation, averaging over requests and both mirror settings.

For numerical cues, we use the executor's own margins and take the uncompressed readout as the action reference. For video, we re-estimate $G$ for the feedback controller and transfer tolerances from exact replay with a single pin to both test positions. We fit the centers using actions computed from training targets, then select codewords from video estimates alone at encoding time. Using the same weights in both steps lets the fixture determine which cue to preserve more precisely within two bytes.

We test when averaging action error over time misranks memories (Sec.~\ref{sec:public}) and how clearance and feedback shape contact risk (Sec.~\ref{sec:mechanism}). We then use fixture-specific calibration to predict when the preferred bit split reverses and test for the same reversal in learned codebooks (Sec.~\ref{sec:allocation}).

\section{When Action Error Misranks Memories}
\label{sec:public}
\label{sec:misrank}

\subsection{Separating content from time}
On RouteStick, the robot chooses a target and a direction around a post at each segment start. Averaging five queries per segment gives the four later predictions four times the weight of that decision. We tested the public LTM-$\pi$ $10\times$ checkpoint~\cite{ltm} on RoboMME's RouteStick~\cite{robomme}, fixing the scoring rules, slot indices and 64 held-out layouts in advance.

Each demonstration spans four to seven segments and occupies 199--349 slots. We retained 16, 32 or 64 evenly spaced slots at their original indices. To isolate the effect of indexing, we selected 175 slots by starting at the endpoints and repeatedly bisecting the longest remaining gap. We either kept their original indices or renumbered the same slots consecutively (175R). In all conditions, we masked discarded slots from attention and retained execution history.

To measure action error, we compared the policy and teacher at matched states with shared noise, taking the root mean square end-effector distance over ten commands. We averaged within layouts and then across layouts, using either all 1,650 queries or the 330 segment starts. Two matched seeds per layout for each of six memories gave 768 closed-loop episodes.

\subsection{How four later queries reverse the ranking}
Renumbering the same 175 slots cut completions from 119 to 53 of 128, a loss of 51.6 points (paired 95\% bootstrap interval over layouts [39.8, 63.3]). Yet 175R beat 16 original slots by 36 episodes, or 28.1 points [15.6, 40.6] (Fig.~\ref{fig:route_rank}). Relative to 16 slots, 175R's error was 5.72\,mm lower at segment starts but averaged 3.95\,mm higher over the four later queries. The four later queries outweighed the first, so the more successful memory had 2.01\,mm \emph{more} error overall. Even among the 24 layouts with exactly four segments, mean error ranked this pair incorrectly 15 times and correctly three times, with six ties (prespecified one-sided sign test $p=0.0038$).

\begin{figure*}[t]
\centering
\includegraphics[trim=0bp 83bp 0bp 75bp,clip,width=.95\textwidth]{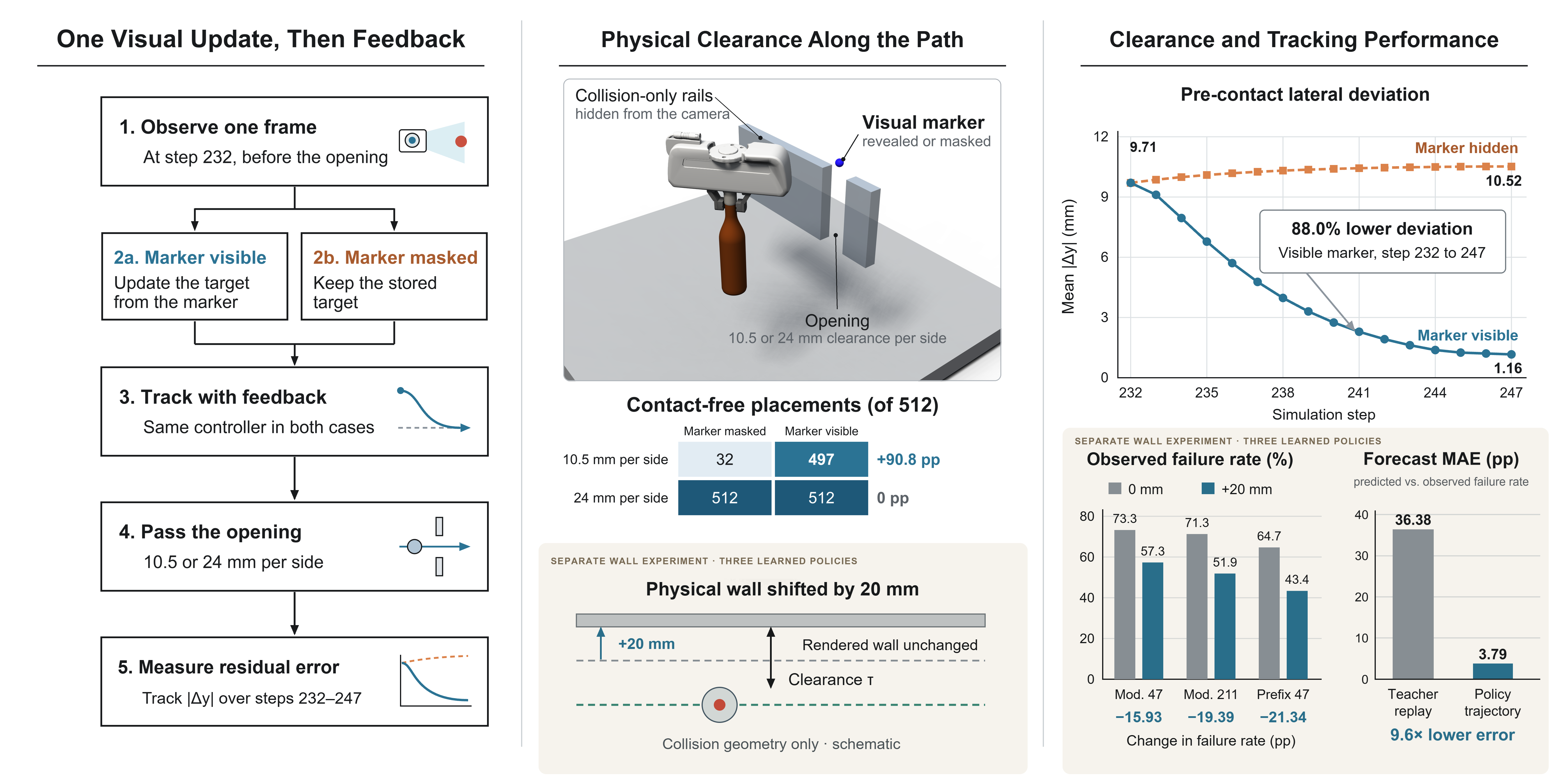}
\caption{\textbf{Clearance determines which errors matter. Feedback determines how much error remains.} Curves coincide across widths through step 247, the last step shared by all 512 sets. Section~\ref{sec:mechanism}-C uses each set's own last step before contact or crossing. In the separate shaded experiment, failure means missing a contact-free placement after route weakening. Forecast MAE covers three learned policies at two wall positions.}
\label{fig:mechanism}
\end{figure*}

\subsection{Segment starts predict progress}
Our registered test compared 175R with 16, 32 or 64 original slots. We scored a ranking as correct when lower error predicted more segments completed on average over two seeds. We averaged untied comparisons within each layout and weighted layouts equally. Ranking accuracy rose from 39.3\% for all queries to 75.9\% for segment starts, a gain of 36.6 points [26.8, 46.4] (Fig.~\ref{fig:route_rank}). Of 56 layouts, 35 improved, 19 were unchanged and two worsened (two-sided sign test $p=1.02\times10^{-8}$). The largest gain came against 16 slots, where 31 corrections and two new errors in 53 comparisons yielded 54.7 points.

Equation~\eqref{eq:reversal} identifies a trade-off as a prerequisite for reversal. We looked for such a trade-off across query times in a post hoc analysis. With original indices, the first and later queries favored the same memory in 194 of 232 untied comparisons. Mean error ranked 189 of those 194 correctly and 32 of the remaining 38, or 221/232 overall (152 ties excluded). On 71 training layouts, the lower-error allocation at matched slot budgets also yielded more completions (Supplement, Sec.~F). Against 175R, later queries favored original indices in all 192 comparisons (64 layouts $\times$ 3 pairs), including the 81 where 175R completed more segments. Scoring the decision itself recovers information that averaging obscures.

Timing alone cannot reveal how much clearance a motion leaves. In the cabinet, commands matched across fixtures until first contact in all 960 paired runs, yet the fixtures ranked the three bit splits in opposite orders (Sec.~\ref{sec:allocation}). We therefore isolate how much error survives feedback and how much room the robot has to absorb it.

\section{How Clearance and Feedback Shape Risk}
\label{sec:mechanism}
\label{sec:why}

\subsection{Matching the change in action}
In the LIBERO cabinet~\cite{libero}, a request selects one of four demonstrated paths, each specifying where to cross and how far to turn the wrist. A \emph{contact-free placement} requires the robot to pick the correct bottle and release it in place without touching the fixture. We also track final placement, which allows contact.

We tested three learned policies. Two modulate a $\pi_{0.5}$ backbone~\cite{pi05} with demonstration memory (seeds 47 and 211), and the third uses a widened memory prefix (seed 47). At each replan we queried the policy at the same state with two demonstrations differing in one cue. We weakened that cue by moving the relevant commands toward the midpoint of the two predictions. Paired runs shared the initial state and policy noise. To compare cues, we matched the sum of squared changes in normalized commands after clipping over the full rollout (the \emph{dose}).

On six development layouts, weakening the wrist cue preserved placement in 34/34, 34/34 and 31/31 matched trials, while weakening the route cue left just 18 placements for each policy. With layouts weighted equally, the gaps were 45.4, 39.5 and 39.2 percentage points (95\% bootstrap intervals [24.9, 64.9], [19.3, 58.5] and [20.8, 56.1]).

\subsection{Moving the collision surface behind a fixed image}
If clearance accounts for the greater cost of a route error, moving the collision surface outward should narrow the gap even when the rendered wall stays in place. We tested three conditions with the same rendered wall. We left the collision surface in place, moved it outward by 20\,mm or disabled wall collisions. We chose the displacement on eight calibration layouts and tested 24 others (16 training and eight development), with two mirror settings and four requests giving 192 starts per policy. All settings used the dose schedule from the unperturbed run with collisions disabled. In both settings, we required the unperturbed run to succeed and both interventions to deliver $96$--$104\%$ of the target dose over the full rollout (Supplement, Sec.~B).

\begin{table}[t]
\centering
\caption{Reduction in the contact-free placement gap (wrist weakened minus route weakened) relative to the original wall, in percentage points. Paired 95\% bootstrap intervals resample layouts. $n$ counts eligible starts per comparison.}
\label{tab:wall}
\footnotesize
\setlength{\tabcolsep}{3pt}
\begin{tabular}{@{}lrlrl@{}}
\toprule
Policy & $n$ & Out by 20\,mm & $n$ & Collision off \\
\midrule
Modulation 47  & 133 & 15.4 [9.5, 21.1] & 136 & 67.2 [60.5, 73.1] \\
Modulation 211 & 136 & 21.3 [14.4, 28.7] & 135 & 64.4 [57.0, 71.9] \\
Prefix 47      & 103 & 19.1 [11.3, 27.3] & 100 & 59.2 [50.0, 68.1] \\
\bottomrule
\end{tabular}
\end{table}

Among the 367 policy--start pairs eligible in all three settings, weakening the route cue left 124 contact-free placements at the original wall, compared with 353 after weakening the wrist cue. Shifting the wall raised the route count to 200 and disabling collisions raised it to 367. Using all eligible pairs for each comparison (Table~\ref{tab:wall}), the gap narrowed by 15.4--21.3 points with the shift and by 59.2--67.2 points with collisions disabled. The latter reductions were 70.7, 62.8 and 60.0 points on the eight development layouts alone. For each policy, all 12 pairs of layouts sharing demonstration sources showed a reduction (two-sided sign flips, $p=0.00049$). Without the realized-dose filter, all 441 eligible route interventions still yielded contact-free placement with collisions disabled.

A learned policy can bring the bottle closer to the wall than the teacher does. On eight calibration layouts we counted how often the same route perturbations exceeded two estimates of tolerance. One came from exact teacher replay. The other used the clearance along the policy's unperturbed path plus the wall shift. We registered both forecasts before screening evaluation runs for collisions (Supplement, Sec.~B).

Using policy trajectories reduced the prespecified Brier score in all six policy--wall combinations (mean 0.370 to 0.230) and cut mean absolute error in predicted failure rates from 36.38 to 3.79 percentage points (Fig.~\ref{fig:mechanism}, shaded panels). Teacher replay predicted a drop of 5.23 points when the wall moved. The policy trajectories predicted 20.27 points, within 1.4 points of the observed 18.89.

\begin{figure*}[t]
\centering
\includegraphics[trim=0bp 6bp 0bp 18bp,clip,width=.95\textwidth]{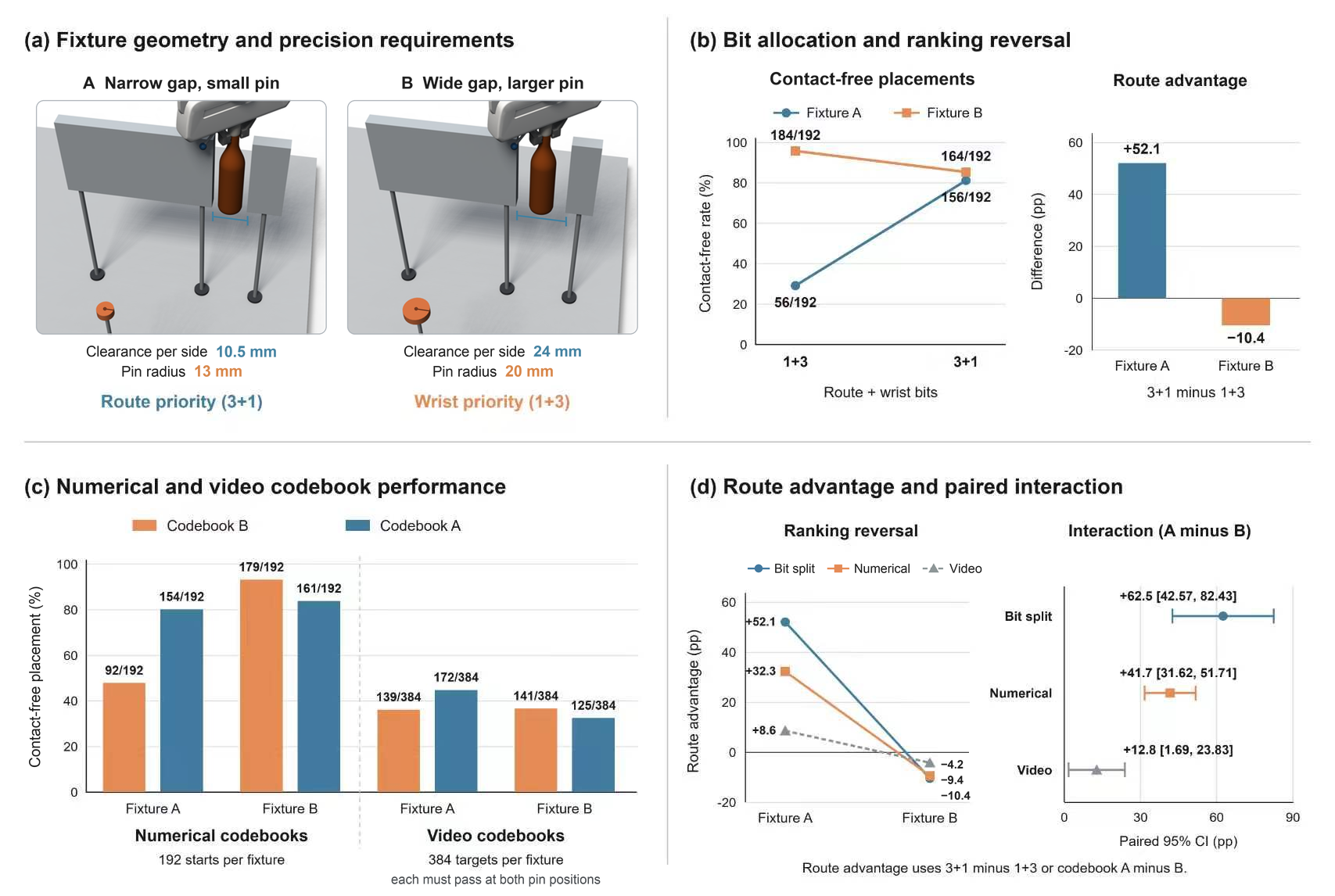}
\caption{\textbf{The fixture reverses the advantage of route precision.} (a) Bars span the opening. Labels give nominal clearance per side. (b,c) Each video target requires contact-free placement and correct directions at both pin positions. (d) The interaction subtracts the advantage on B from that on A. Paired 95\% intervals use 24 layouts for bit splits and numerical codes and 16 new layouts for video.}
\label{fig:fixture}
\end{figure*}

\subsection{Feedback before contact}
To isolate how much error feedback can remove before contact, we shifted the stored crossing point by $\pm10.5$\,mm in a fixture with two rails hidden from the camera. We varied clearance per side (10.5 or 24\,mm) and digitally masked or revealed a crossing marker. At step 232 a programmed switch selected the marker location from one camera frame when visible and retained the stored target otherwise. The same controller then tracked the selected target (Supplement, Sec.~A).

At both widths, mean absolute lateral deviation from the unperturbed path started at 9.71\,mm. At each matched set's last common step before contact or crossing, 10.51\,mm remained under masking and 1.12\,mm with the marker visible. Final placement missed the effect of this correction entirely. All 2,048 trials placed the bottle, yet in the narrow gap visibility raised contact-free placements from 32 to 497 of 512. In the wide gap both conditions reached 512/512 (Fig.~\ref{fig:mechanism}, center). The same correction thus yielded a 90.82-point larger gain in the narrow gap (95\% interval [82.42, 97.07], 16 layout clusters).

The same pattern held when we reduced the stored wrist turn by 0.1925\,rad. Seeing the pin raised contact-free placements from 0 to 57 of 64 at a radius of 20\,mm, while both conditions reached 64/64 at 13\,mm (interaction 89.06 points [79.69, 96.88]). Here the required turn was fixed. We next vary the angle and use fixture-specific calibration to predict when precision should shift from route to wrist.

\section{Predicting Allocation Reversals}
\label{sec:allocation}\label{sec:alloc}

\subsection{What a success count misses}
We write $b_{\rm route}{+}b_{\rm wrist}$ for the bits assigned to crossing position and wrist angle in each segment. In an initial two-byte experiment, $2{+}2$ and $3{+}1$ each met the strict success criterion in 11 of 16 calibration trials, yet total rail contact lasted 0.59\,s with the equal split and only 0.17\,s with $3{+}1$. The tie rule chose equal bits, while a rule using known clearance chose $3{+}1$. Both splits placed every bottle in 40 paired trials. Shifting one bit to the route prevented contact in 13 cases and introduced it in three, raising contact-free placements from 22 to 32 (gain 25.0 points [15.0, 37.5], Fig.~\ref{fig:concept}e).

A success count requires testing each split, whereas the estimator in Sec.~\ref{sec:estimator} can score all candidates from the same cue perturbations. We compared the two approaches on 256 development starts by dividing 16 layout pairs into disjoint halves 1,000 times. One half supplied calibration runs, and the other 128 starts ranked splits by strict success, which requires contact-free placement with the requested route and wrist alignment. For this fixture and controller, we calibrated tolerances once (768 replays) and reused them across all 11 splits. We report that cost separately from the rollouts used to select a split (Supplement, Sec.~C).

We interpolated between measured costs to compare both selectors at 27 rollouts. The estimator picked a top-scoring two-byte split in 95.0\% of draws versus 83.8\% for success counts (gain 11.16 points, paired bootstrap 95\% CI [8.65, 13.69]). By 48 rollouts, success counts had caught up (94.7\% versus 94.1\%). With four bytes, the same perturbations let us score seven splits. With all 128 calibration starts, the two methods achieved 96.47\% and 97.31\% strict success. At the small budget, the estimator achieved 97.5\% at a median cost of 26 rollouts and success counts achieved 81.3\% at 24 (Supplement, Sec.~C).

\subsection{Predicting the reversal before execution}
Fixture A leaves 10.5\,mm of clearance on either side of the bottle and uses a pin of radius 13\,mm. Fixture B widens the clearance to 24\,mm and increases the radius to 20\,mm. We kept the learned waypoint readout and feedback controller fixed. We ran three splits and two controls from each of 192 matched starts. In every pair, the commands agreed until first contact in either run.

We calibrated on eight layouts and recorded our choices and forecasts before testing on 24 others. Action error favored $1{+}3$ on both fixtures. With either tolerance estimate, Eq.~\eqref{eq:fourbits} selected $3{+}1$ on A and $1{+}3$ on B, the highest-scoring splits on their respective fixtures (Fig.~\ref{fig:concept}b,c). To forecast the six success rates, we estimated the probabilities of clearing the rails and pin from the full directional curves and multiplied them. Mean absolute error was 4.29 points with replay and 2.35 with the executor's own margins (Supplement, Sec.~D).

The advantage of $3{+}1$ over $1{+}3$ swung from $+52.08$ points on A to $-10.42$ on B, a prespecified interaction of $+62.50$ [42.57, 82.43] ($p=1.62\times10^{-5}$). For all three interactions in Fig.~\ref{fig:fixture}d we use paired 95\% $t$ intervals and exact two-sided sign flips over layouts. Switching to $1{+}3$ on B eliminated 28 pin contacts at the cost of eight new rail contacts. Across fixtures, calibration yielded 340/384 contact-free placements, 100 more than the 240 achieved by the split that minimized action error on both fixtures. Always protecting the route yielded 320 (Supplement, Secs.~D and H).

\subsection{Learning codebooks with consequence weights}
To let a codebook learn the trade-off, we used two bits per segment to index one of four learned pairs of crossing distance and wrist angle. With two additional sign bits per segment, the four paths still occupy two bytes. The encoder knows the fixture and stores the shared codebook separately. We used Eq.~\eqref{eq:lw} for fitting and encoding and tested each codebook on both fixtures.

With equal action weights, the cost of a standardized cue error scales with $(J_k\sigma_k)^2$. In numerical calibration, a shift of $0.25\sigma_k$ produced a mean squared command change 26.5 times as large for the wrist as for the route (118 matched pairs). At the same standardized shift in video calibration, mean $\|\Delta a\|_2$ was 5.17 times as large for the wrist (Sec.~\ref{sec:theory}-E). Equal weights gave the smallest wrist errors and largest route errors in both sets of compressed codes. Codebook A traded wrist precision for route precision relative to B (Supplement, Sec.~E).

\textbf{Numerical demonstrations.}
We fitted the codebooks on 256 synthetic demonstrations, selected among three initializations on 128 others and evaluated on the 24 layouts used for bit splits. Codebook A's advantage over B changed from $+32.29$ to $-9.38$ points, an interaction of $+41.67$ [31.62, 51.71] ($p=7.15\times10^{-7}$). On fixture B, switching from codebook A to B turned 27 pin collisions into contact-free placements and nine contact-free placements into rail collisions. In an exploratory comparison weighting both fixtures equally, matching the codebook to the fixture yielded 333/384 contact-free placements versus 232/384 with equal action weights, a gain of 26.30 points [19.34, 33.26]. On narrow rails alone, the gain was 54.17 points [39.35, 68.99] (Holm $p=8.6\times10^{-6}$).

\textbf{RGB demonstrations.}
We fitted readouts for both cues on frozen video features from 12 layouts and used one feedback controller for all decoded commands. We transferred weights from single-pin calibration to a test in which each target counted once and required contact-free placement with correct directions at both pin positions. We froze the codebooks and registered the comparison on 16 new layouts. Codebook A passed 33 more targets than B at the narrow rails and 16 fewer at the larger pin, an interaction of $+12.76$ points [1.69, 23.83] ($p=0.0264$).

Among compressed codes, A scored highest on the narrow rails, beating equal weights by 11.46 points [3.83, 19.09] (Holm $p=0.031$). At the larger pin, equal weights scored highest, while B beat a fixed twentyfold route weight by 20.05 points [15.11, 25.00] (Holm $p=0.00073$). Because single-pin calibration gave B a route-to-wrist weight ratio of 3.55, equal weights placed the greatest relative emphasis on wrist precision. The exploratory interaction between A and equal weights, first observed in an eight-layout pilot, recurred on the new layouts at $+22.66$ points [9.51, 35.80] (unadjusted $p=0.00073$, Supplement, Sec.~E).

Matching the codebook to the fixture yielded 313/768 passes. The estimated gain was 2.21 points over equal weights [$-2.07$, 6.49] (Holm $p=0.318$) and 13.93 over the fixed twentyfold route weight [8.84, 19.02] (Holm $p<0.001$). Across all three comparisons in Fig.~\ref{fig:fixture}d, the encoding that preserved route position more precisely led at the narrow rails. Widening the gap and enlarging the pin reversed that ranking even for cues read from video.

\section{Discussion and Limitations}
\label{sec:disc}

On RouteStick, scoring the moment of target selection raised ranking accuracy from 39.3\% to 75.9\% (Fig.~\ref{fig:route_rank}). The cabinet explains why choosing the right moment can only go so far. Switching fixtures left each split's mean absolute and mean squared action errors unchanged at all 64 calibration starts. Any fixed score of the commands shared up to first contact must rank the splits identically on both fixtures. The margins at the rails and pin changed, reversing the ranking by contact-free placement (Fig.~\ref{fig:fixture}).

With four bits per segment, every extra bit for the route costs a bit of wrist precision. Equation~\eqref{eq:reversal} shows when the physical margins justify that trade. A teacher and a learned policy can take different paths through the same opening, so the relevant clearance is the one along the executing policy's own unperturbed path. The feedback experiment shows how clearance changes the value of a correction. At both widths, seeing the marker reduced pre-contact lateral error by 9.40\,mm relative to masking. That correction raised contact-free placement by 90.8 points in the narrow gap and by zero in the wide gap, where the bottle already had room to pass (Fig.~\ref{fig:mechanism}).

\textbf{Limitations.}
All experiments ran in simulation. The cabinet encoder knew the fixture, and the video codebooks used frozen features. For unfamiliar fixtures, a robot would need to estimate margins from perception before assigning bits. Equation~\eqref{eq:lw} offers a training objective for testing this approach in an end-to-end VLA compressor.

Under the distortion model in Sec.~\ref{sec:theory}-C, one more bit for cue $i$ reduces its mean squared error to one quarter of its current value. The predicted cost falls by $\tfrac{3}{4}r_i e_i$, where $r_i e_i$ estimates the mean squared fraction of the margin consumed. \emph{Give the next bit to the cue whose error still consumes the largest share of the available margin after feedback.}

\par\medskip
\noindent\textbf{Use of generative AI.} We used generative AI tools to improve the visual clarity of the figures and polish the manuscript.\par
\renewcommand{\bibfont}{\fontsize{9pt}{10.55pt}\selectfont}
\setlength{\bibsep}{0pt plus 0.3pt}
\bibliographystyle{plainnat}
\bibliography{refs}

@inproceedings{robomme,
  title     = {{RoboMME}: Benchmarking and Understanding Memory for Robotic Generalist Policies},
  author    = {Dai, Yinpei and Fu, Hongze and Lee, Jayjun and Liu, Yuejiang and Zhang, Haoran and Yang, Jianing and Finn, Chelsea and Fazeli, Nima and Chai, Joyce},
  booktitle = {International Conference on Machine Learning (ICML)},
  year      = {2026},
  note      = {arXiv:2603.04639}
}

@article{mikasa,
  title   = {{MIKASA-Robo-VLA}: Benchmarking Memory in {VLA} Models for Long-Horizon Manipulation},
  author  = {Cherepanov, Egor and Kachaev, Nikita and Panov, Aleksandr I. and Kovalev, Alexey K.},
  journal = {arXiv preprint arXiv:2610.00604},
  year    = {2026}
}

@inproceedings{nativemem,
  title     = {{NativeMEM}: Native Memory Compression for Long-Horizon Robotic Manipulation},
  author    = {Wang, Ziye and Shi, Modi and Ni, Chaojun and Yang, Jiazhi and Li, Mengdi and Su, Zhizhong and Lin, Tianwei and Li, Hongyang},
  booktitle = {Conference on Robot Learning (CoRL)},
  year      = {2026},
  note      = {arXiv:2607.06678}
}

@article{momentmem,
  title   = {{MomentMem}: Memorizing Key Moments for Robot Manipulation},
  author  = {Zhao, Guangyu and Zhang, Yongchang and Jiang, Ruizhang and Yu, Zhihong and Zhang, Yuhao and Wu, Tao and Zhou, Qimin and Shi, Kunsong and Wen, Haoran and Zhang, Zeyu and Li, Yin and Zhan, Kun and Zhong, Yiwu},
  journal = {arXiv preprint arXiv:2611.26745},
  year    = {2026}
}

@article{memer,
  title   = {{MemER}: Scaling Up Memory for Robot Control via Experience Retrieval},
  author  = {Sridhar, Ajay and Pan, Jennifer and Sharma, Satvik and Finn, Chelsea},
  journal = {arXiv preprint arXiv:2510.20328},
  year    = {2025}
}

@article{vlaacl,
  title   = {{VLA-ACL}: Action-Consistent Visual Token Pruning for Efficient Vision-Language-Action Models},
  author  = {Du, Owen and Yue, Yang and Zhang, Jie and Pi, Jiaqi and Chen, Chi Bene and Huang, Gao},
  journal = {arXiv preprint arXiv:2610.08133},
  year    = {2026}
}

@article{apsvla,
  title   = {{APS-VLA}: Action-Guided and Future-Aware Token Pruning for Efficient Vision-Language-Action Models},
  author  = {Xing, Xiaoyang and Feng, Chun-Mei and Cohn, Anthony and Gong, Xiaoliang and Nandi, Asoke},
  journal = {arXiv preprint arXiv:2611.13030},
  year    = {2026}
}

@article{actionjnd,
  title   = {Just Noticeable Difference Modeling for Token Compression in Vision-Language-Action Models},
  author  = {Li, Zhuoyuan and Zhao, Rui and Wang, Jin and Zhu, Hanwei and Zhang, Cong and Valenzise, Giuseppe and Lin, Weisi and Lam, Kin-Man},
  journal = {arXiv preprint arXiv:2608.21247},
  year    = {2026}
}

@article{gateprov,
  title   = {The Gate, Not the Cache: Gate Provenance Bounds the Closed-Loop Reliability of Training-Free {VLA} Token Skipping},
  author  = {Luo, Qi and Liu, Shuaijun and Zhao, Hao and Li, Kunlin and Wang, Xiaobo and Su, Ningxing and Wang, Dongsheng and Chen, Yun},
  journal = {arXiv preprint arXiv:2608.00391},
  year    = {2026}
}

@article{prunecheck,
  title   = {{PruneCheck}: Closed-Loop Selection for Safe Pruning of Vision-Language-Action Policies},
  author  = {Thanh, Duy Tran and Doan, Thien-Phuc and Nguyen-Vu, Long and Khanh, Ngo Tan Vu},
  journal = {arXiv preprint arXiv:2611.40453},
  year    = {2026}
}

@inproceedings{libero,
  title     = {{LIBERO}: Benchmarking Knowledge Transfer for Lifelong Robot Learning},
  author    = {Liu, Bo and Zhu, Yifeng and Gao, Chongkai and Feng, Yihao and Liu, Qiang and Zhu, Yuke and Stone, Peter},
  booktitle = {Advances in Neural Information Processing Systems (NeurIPS), Datasets and Benchmarks Track},
  year      = {2023}
}

@article{pi05,
  title   = {$\pi_{0.5}$: a Vision-Language-Action Model with Open-World Generalization},
  author  = {{Physical Intelligence} and Black, Kevin and others},
  journal = {arXiv preprint arXiv:2504.16054},
  year    = {2025}
}

@article{taskquant,
  title   = {Hardware-Limited Task-Based Quantization},
  author  = {Shlezinger, Nir and Eldar, Yonina C. and Rodrigues, Miguel R. D.},
  journal = {IEEE Transactions on Signal Processing},
  volume  = {67},
  number  = {20},
  pages   = {5223--5238},
  year    = {2019}
}

@article{jedi,
  title   = {{JEDI}: Joint-Embedding Demonstration Compression for In-Context Imitation Learning},
  author  = {Liang, Jiazhao and He, Zhewen and Yuan, Shuaihang and Huang, Hao and Fang, Yi},
  journal = {arXiv preprint arXiv:2610.40356},
  year    = {2026}
}

@article{ltm,
  title   = {{LTM}: Latent Transition Based In-Context Memory for Vision-Language-Action Models},
  author  = {Sun, Qixin and Gao, WenLong and Chen, Xiansheng and Wang, Zhongyuan and Liu, Si and Wang, Pengwei},
  journal = {arXiv preprint arXiv:2610.21362},
  year    = {2026}
}

@book{cover,
  title     = {Elements of Information Theory},
  author    = {Cover, Thomas M. and Thomas, Joy A.},
  edition   = {Second},
  publisher = {Wiley},
  year      = {2006}
}

@article{clockvla,
  title   = {Is Your Robot's Memory Just a Clock? Temporal Shortcuts in Memory-Augmented {VLA} Policies},
  author  = {Zhang, Chubin and An, Bo},
  journal = {arXiv preprint arXiv:2611.14488},
  year    = {2026}
}

@article{cma,
  title   = {Memory That Changes Action Is Not Memory That Guides It: Counterfactual Auditing of History-Conditioned Robot Policies},
  author  = {Zhang, Jiajie and Xiang, Yankai and Chen, Changhao},
  journal = {arXiv preprint arXiv:2609.27247},
  year    = {2026}
}

@article{carryq,
  title   = {{CarryQ}: Temporal Error Compensation for Robot Action Tokenization},
  author  = {Liu, Shuaijun and You, Feiyang and Zhang, Chenglong and Hao, Shuyang and Wu, Chengyu and Su, Ningxin},
  journal = {arXiv preprint arXiv:2611.35389},
  year    = {2026}
}

@article{ease,
  title   = {{EASE}: Guiding Vision-Language-Action Model Quantization with Execution-Aware Sensitivity},
  author  = {Liu, Xingyu and Chen, Xinqi and Zhang, Yipu and Liang, Jiawei and Chen, Zhaohui and Xu, Jiang and Zhang, Wei},
  journal = {arXiv preprint arXiv:2612.19715},
  year    = {2026}
}

@article{prism,
  title   = {{PRISM}: Precision Forcing for Generalist Vision-Language-Action Policies},
  author  = {Yue, Chenghao and Li, Peiyan and Wang, Hao and Lv, Lei and Chen, Jiahao and Liu, Huaping and Luo, Yu and Zhang, Yuanlong},
  journal = {arXiv preprint arXiv:2610.14704},
  year    = {2026}
}

@article{pedram,
  title   = {Communication-Aware Map Compression for Online Path-Planning: A Rate-Distortion Approach},
  author  = {Pedram, Ali Reza and Psomiadis, Evangelos and Maity, Dipankar and Tsiotras, Panagiotis},
  journal = {arXiv preprint arXiv:2506.20579},
  year    = {2025}
}

@article{misra,
  title   = {Distributed Scalar Quantization for Computing: High-Resolution Analysis and Extensions},
  author  = {Misra, Vinith and Goyal, Vivek K. and Varshney, Lav R.},
  journal = {IEEE Transactions on Information Theory},
  volume  = {57},
  number  = {8},
  pages   = {5298--5325},
  year    = {2011},
  doi     = {10.1109/TIT.2011.2158882}
}

@article{kostina,
  title   = {Rate-Cost Tradeoffs in Control},
  author  = {Kostina, Victoria and Hassibi, Babak},
  journal = {IEEE Transactions on Automatic Control},
  volume  = {64},
  number  = {11},
  pages   = {4525--4540},
  year    = {2019},
  doi     = {10.1109/TAC.2019.2912256}
}
\clearpage
\pdfbookmark[1]{Supplementary material}{supplement}
\noindent{\large\bfseries Supplement to Section V}\par
\medskip
\noindent\textbf{A. How the controller uses the marker}\par
\smallskip
\noindent\emph{Response to the marker and memory.}
At step 232 we moved the visible marker or changed the demonstration under masking. Gain is the dot product of the first action change and the teacher's correction divided by the squared norm of the correction. Both learning rates used the same architecture, seed and eight pairs from two development layouts.

\begin{center}
\small
\setlength{\tabcolsep}{4.1pt}
\begin{tabular}{@{}lrr@{}}
\toprule
 & \multicolumn{2}{c}{Median first-action gain}\\
Learning rate & Move marker & Change memory under mask\\
\midrule
$10^{-5}$ & 0.677 & 0.029\\
$3\times 10^{-5}$ & 0.767 & 0.006\\
\bottomrule
\end{tabular}
\end{center}

Because neither masked gain reached the prespecified threshold of 0.5, we used a programmed switch to isolate how changing the controller's input affects contact.

\emph{Image and implementation checks.}
Under masking, a predictor trained on visible markers gave a mean error of 117.43\,mm versus 113.14\,mm for a constant. Since the errors differed, we replaced the original equality criterion before the factorial experiment. The masked images met the revised criteria. They were identical across targets, side prediction was at chance (50\%) and the predictor performed no better than the constant.

We localized the marker from one calibrated frame, retaining the stored route under masking. In a check with 256 starts, moving the marker gave a median crossing response of 0.898 when visible and zero when masked. In the factorial experiment the detector found the marker in 1,024/1,024 visible and 0/1,024 masked frames.

\emph{Timing and matching.}
We used 32 layouts, two mirror settings, four requests and both signs of the 10.5\,mm shift. Each of the 512 matched sets included four perturbed runs and their zero-shift counterparts. We measured the terminal deviation at the last common step before any of the eight runs touched a rail or crossed the gap. Visibility reduced this deviation by 9.40\,mm (95\% interval [9.38, 9.42]). All sets contributed to steps 232--247 in Fig.~3, but only 206 and 29 were still eligible at steps 248 and 249, respectively.

All 15 visible-marker contacts occurred at step 249. In these cases the marker localization error averaged 0.77\,mm, and one step before contact the bottle was 5.97\,mm from its target on average. Figure~3 measures deviation from the unperturbed path.

For the wrist test we used two turn directions per layout. The same detector examined a single frame at step 155 in both visibility conditions. If the pin was undetected, the controller retained the reduced turn. Exact pin geometry and a fixed 0.62\,rad turn in the demonstrated direction each cleared 64/64 at both radii. For both factorial tests, the interaction is the visibility gain at the tighter setting minus the gain at the looser setting. We used 10,000 paired bootstrap draws of 16 adjacent-layout clusters, stratified by source.

\newpage
\noindent\textbf{B. Comparing wall positions and forecasts}\par
\smallskip
\noindent\emph{Eligibility.}
Each policy supplied 192 starts. For each wall comparison, we required clean success in both settings and enough available command change on the clean trajectory with collisions disabled to deliver the target dose (2.24009) for either intervention. Table~I in the main paper also requires both full-rollout doses to be within 4\% of target in both settings. On the original wall, weakening the route cue for Prefix 47 led to 62 contacts among starts matched to the disabled condition. Of these, 58 preceded delivery of 96\% of the dose.

\begin{center}
\small
\setlength{\tabcolsep}{3.1pt}
\begin{tabular}{@{}lrrr@{}}
\toprule
Eligible sets & Mod.~47 & Mod.~211 & Prefix 47\\
\midrule
Original and shifted & 133&136&103\\
Original and disabled &136&135&100\\
All three settings &133&135&99\\
Capacity check only$^*$ &158&143&140\\
Forecast, each wall position &160&163&119\\
\bottomrule
\end{tabular}\par
\smallskip
{\footnotesize $^*$Original and disabled walls. Both clean runs must still succeed.}
\end{center}

With collisions disabled, route weakening yielded 441/441 contact-free placements under the capacity check. Including starts that failed the clean check gave 189/189, 184/188 and 171/189. We reused trajectories that passed a substep collision check for the new wall position. These deterministic replays share their histories until first contact.

\emph{Forecasts.}
For each policy we measured displacement $d$ toward the wall on eight calibration layouts (55, 51 and 34 eligible starts). Teacher replay gave tolerances of 15.86 and 35.90\,mm at 90\% contact-free success. The policy-based forecast used the clearance $m$ on the unperturbed path as it passed the wall center. At outward shift $\delta$ we estimated $\Pr(d-m>\delta)$ by averaging exceedances first within layouts and then across layouts. We registered this additional forecast after examining calibration data, before collision screening on the evaluation layouts.

Eligibility for scoring depended only on the run with wall collisions disabled, including a matched route dose and a valid displacement. Each forecast applied to all eligible starts for its policy and wall position. We averaged the squared difference between predicted probability and binary failure (Brier score) within layouts and weighted the 24 layouts equally. We summarized the six absolute errors and the mean drops after evaluation. The difference between the forecast and observed drops is 1.3872 points before rounding (20.2728 versus 18.8856).

Although the forecast missed which policy benefited most, it captured the average drop. Pooling predictions across policies at each wall position gave 5.16 points of mean absolute error and increased mean Brier score by 0.00125 (paired 95\% interval $[-0.00397,0.00657]$, two-sided sign flips over 12 layout pairs, $p=0.675$), conditional on the calibration sample.

\clearpage
\noindent{\large\bfseries Supplement to Section VI and RouteStick control}\par
\medskip
\noindent\textbf{C. Choosing a split from development rollouts}\par
\smallskip
\noindent\emph{Costs.}
On eight layouts, 576 exact replays and 192 repeats for time-matched deviations gave tolerances of 1.762\,mm and 0.182\,rad. All three budgets and 11 splits shared this calibration for the same fixture and controller. On 32 development layouts we collected 256 clean runs, 3,026 perturbations and 2,816 evaluations of 11 splits (one, three and seven at one, two and four bytes). We skipped out-of-range offsets. Both selectors pay for one reference per start plus all executed perturbations or tested splits, including failures. Action scores require one reference. Geometry and equal bits require none.

\emph{Selection and execution.}
Each of 1,000 draws split official and generated layout pairs evenly between calibration and evaluation. We interpolated at adjacent realized costs. Selection credits any top split on the evaluation half. Execution measures the selected split's strict success there. At 27 rollouts we used 10,000 paired bootstrap draws conditional on the archive.

\begin{center}
\small
\setlength{\tabcolsep}{4pt}
\begin{tabular}{@{}lrr@{}}
\toprule
Two bytes, 27 rollouts & Selection (\%) & Execution (\%)\\
\midrule
Physical deviations & 94.99 & 86.70\\
Success counts & 83.83 & 82.25\\
\bottomrule
\end{tabular}
\end{center}

The estimator gained 6.34 points [4.73, 8.13] over absolute action error (80.36\% strict success) and trailed known geometry (88.16\%) by 1.46 points [0.90, 2.10]. In the earlier two-start analysis, the best split in each draw averaged 88.13\% versus 79.00\% for absolute action error, leaving at most 9.13 points of improvement. We revised the original 15-point criterion after observing these development results.

\emph{Four bytes.}
The smaller budget in Sec.~VI-A paid for two starts with the estimator and typically three for success counts. With all 128 starts the estimator often selected $6{+}2$ when $7{+}1$ led. Over 1,000 draws, the best split in each draw averaged 98.47\% strict success.

\begin{center}
\small
\setlength{\tabcolsep}{4pt}
\begin{tabular}{@{}lrr@{}}
\toprule
Four bytes, 128 starts & Selection (\%) & Execution (\%)\\
\midrule
Physical deviations & 12.0 & 96.47\\
Success counts & 72.2 & 97.31\\
\bottomrule
\end{tabular}
\end{center}

The estimator missed the best split more often, but those misses tended to cost less. In a post hoc analysis of each method's own misses, strict success fell short of the best by 2.27 points on average for the estimator (880 draws) and 4.17 for counts (278 draws).

\medskip
\noindent\textbf{D. Predicting the six placement rates}\par
\smallskip
\noindent We recorded choices and forecasts on eight layouts before evaluating four requests and two mirror settings on each of 24 others. Controls used unquantized readout or exact replay.

Allocation uses the tighter directional tolerance. Forecasts retain both directions, multiply rail and pin clearance probabilities assuming independence, then average over targets. Replay uses empirical success curves. Own-path forecasts count how many of 64 uncompressed paths have sufficient directional clearance.

\begin{center}
\small
\setlength{\tabcolsep}{4pt}
\begin{tabular}{@{}lrrrr@{}}
\toprule
Fixture & Split & Replay (\%) & Own path (\%) & Observed (\%)\\
\midrule
A & $1{+}3$ & 42.60 & 32.71 & 29.17 \\
A & $2{+}2$ & 65.24 & 60.09 & 60.42 \\
A & $3{+}1$ & 82.62 & 79.69 & 81.25 \\
\midrule
B & $1{+}3$ & 96.02 & 96.32 & 95.83 \\
B & $2{+}2$ & 90.60 & 86.49 & 89.06 \\
B & $3{+}1$ & 81.03 & 79.82 & 85.42 \\
\bottomrule
\end{tabular}
\end{center}

Direction checks changed no candidate outcome. With 12 adjacent layout pairs, both bit and numerical interactions gave $p=0.00098$. In the prespecified secondary comparison on B, $1{+}3$ led $2{+}2$ by 6.77 points [$-0.53$, 14.07] (Holm $p=0.184$). Figure~4 uses pointwise intervals. Each experiment adjusted its six within-fixture comparisons by Holm's method.

\medskip
\noindent\textbf{E. What the codebooks retained}\par
\smallskip
\noindent\emph{Sensitivity.}
Matching start, sign and standardized shift ($0.25\sigma_k$) gave mean squared command changes of 0.06316 for route and 1.67453 for wrist (118 numerical pairs). At $0.5\sigma_k$ the ratio was 26.58 (100 pairs).

\emph{Reconstruction.}
On 96 numerical segments, changing from codebook A to B raised route RMSE from 2.49 to 8.82\,mm and reduced wrist RMSE from 102.1 to 28.0\,mrad. Equal weights gave 10.44\,mm and 22.9\,mrad. For the 384 RGB targets the corresponding mean absolute errors were 6.73 and 8.37\,mm, and 81.5 and 59.8\,mrad. Equal weights gave 10.09\,mm and 52.3\,mrad.

\emph{Video test.}
We reused the frozen readout and codebooks from an eight-layout pilot (A versus B interaction $+16.67$ points [$-5.60$, 38.93], $p=0.188$). We analyzed the 16 new layouts separately. Each supplied 24 targets with three crossing distances (93, 108 and 123\,mm) and three turn angles (0.564, 0.679 and 0.794\,rad). Single-pin calibration gave route-to-wrist weights of 2,234 and 3.55 for A and B. The tenfold and twentyfold controls passed 205 and 206 of 768 targets. Matching versus these two controls and equal weights formed a separate Holm family ($p=0.318$ versus equal weights).

\emph{Layout pairing.}
For the registered video interaction, grouping adjacent layouts into eight pairs gave $+12.76$ points [$-2.21$, 27.73], $p=0.109$. The exploratory interaction comparing A with equal weights was $+22.40$ points in the pilot. On new layouts the eight-pair estimate was $+22.66$ [6.52, 38.79], nominal $p=0.0078$. This interaction was outside the registered families.

Section~H reports within-fixture contrasts and Sec.~I examines the effect of target angle on fixture B.

\medskip
\noindent\textbf{F. Fixed-budget RouteStick comparison (Section IV)}\par
\smallskip
On 71 training layouts we kept 32 slots for five segments and 64 for six. Favoring segments before a labeled change in motion yielded 27 successes versus one for the reverse allocation (mean error 4.85 versus 6.71\,mm). Uniform allocation yielded 23 (gain over uniform 5.6 points [$-2.8$, 14.1]).

\clearpage
\noindent\textbf{G. RouteStick errors and completions (Section IV)}\par
\smallskip
\begin{table}[!ht]
\centering
\caption{RouteStick. Errors in mm relative to the teacher. \emph{Later} covers the four queries after each segment start, a post hoc breakdown. Success counts complete episodes.}
\label{tab:route}
\footnotesize
\setlength{\tabcolsep}{4pt}
\begin{tabular}{@{}lrrrr@{}}
\toprule
Demonstration & All & Starts & Later & Success / 128 \\
\midrule
Full & 3.03 & 7.99 & 1.79 & 125 \\
Original 175 & 3.18 & 8.56 & 1.84 & 119 \\
Original 64 & 4.23 & 13.35 & 1.94 & 85 \\
Original 32 & 6.00 & 22.05 & 1.99 & 51 \\
Original 16 & 7.84 & 31.13 & 2.01 & 17 \\
Renumbered 175 & 9.85 & 25.41 & 5.96 & 53 \\
\bottomrule
\end{tabular}
\end{table}
\noindent
Within each layout we recover the mean over later queries by subtracting the first error from five times the overall mean and dividing by four. Each of 64 layouts contributes two episodes per memory.

\bigskip
\noindent\textbf{H. Contact-free placements by encoding (Section VI)}\par
\begin{table}[!ht]
\centering
\caption{Contact-free placements by fixture. Each numerical column covers 192 starts. Each RGB column covers 384 targets. An RGB target must pass both pin positions with the correct directions. Bold marks the best split or compressed code in each column.}
\label{tab:fixture-swap}
\small
\setlength{\tabcolsep}{4pt}
\begin{tabular}{@{}lrrrr@{}}
\toprule
& \multicolumn{2}{c}{Numerical} & \multicolumn{2}{c}{RGB} \\
\cmidrule(lr){2-3}\cmidrule(l){4-5}
Memory & A & B & A & B \\
\midrule
Unquantized readout & 190 & 192 & 201 & 203 \\
\midrule
$3{+}1$ (route) & \textbf{156} & 164 & -- & -- \\
$2{+}2$ (equal bits) & 116 & 171 & -- & -- \\
$1{+}3$ (wrist) & 56 & \textbf{184} & -- & -- \\
\midrule
Codebook A & \textbf{154} & 161 & \textbf{172} & 125 \\
Codebook B & 92 & 179 & 139 & 141 \\
Equal action weights & 50 & \textbf{182} & 128 & \textbf{168} \\
Route weight $\times 20$ & 112 & 169 & 142 & 64 \\
Route weight $\times 10$ & -- & -- & 142 & 63 \\
\bottomrule
\end{tabular}
\end{table}

\noindent
\emph{Matched codes.}
We sum the narrow-rail count for codebook A and the large-pin count for codebook B. This gives 333/384 placements on numerical cues and 313/768 on video. The equal-weight totals are 232 and 296. A fixed twentyfold route weight gives 281 and 206.

\newpage
\emph{Within-fixture comparisons.}
The table gives the advantage in percentage points of $3{+}1$ over $1{+}3$ or codebook A over B, with paired 95\% intervals. Figure~4 subtracts the unrounded estimate on B from that on A.

\begin{center}
\footnotesize
\setlength{\tabcolsep}{3pt}
\begin{tabular}{@{}lrr@{}}
\toprule
 & Fixture A & Fixture B\\
\midrule
Bit split & $+52.08$ [36.24, 67.93] & $-10.42$ [$-17.32$, $-3.51$]\\
Numerical & $+32.29$ [21.74, 42.84] & $-9.38$ [$-17.20$, $-1.55$]\\
Video & $+8.59$ [$-2.77$, 19.96] & $-4.17$ [$-8.53$, 0.20]\\
\bottomrule
\end{tabular}
\end{center}
Both within-fixture video comparisons gave Holm $p=0.291$. On fixture B, codebook B scored 7.03 points below equal weights (B minus equal [$-14.40$, 0.34], Holm $p=0.291$).

\bigskip
\noindent\textbf{I. Where the video codes differ (post hoc)}\par
\smallskip
On the large-pin fixture, a fixed twentyfold route weight produced slightly lower decoding RMSE than codebook B for both cues (8.94 versus 9.36\,mm for route and 63.06 versus 64.16\,mrad for wrist). Yet codebook B passed 77 more targets. To locate the difference, we split the same 384 targets by the required turn angle.

\begin{center}
\small
\setlength{\tabcolsep}{5pt}
\begin{tabular}{@{}lrrr@{}}
\toprule
Target angle & Route $\times 20$ & Codebook B & Equal weights\\
\midrule
$0.564$ rad & 0 & 58 & 35\\
$0.679$ rad & 64 & 83 & 68\\
$0.794$ rad & 0 & 0 & 65\\
\midrule
All three & 64 & 141 & 168\\
\bottomrule
\end{tabular}
\end{center}

\emph{Fixed route weight.}
Each angle contributes 128 targets. At the lowest angle, the robot hit the pin on all 128 targets with the fixed weight and on 69 with B. Here 59 decoded turns from B fell within 50\,mrad of the target, compared with none under the fixed weighting. B gained 58 passes at this angle and another 19 at the middle angle.

\emph{Equal weights.}
B gained 38 passes over equal weights across the two lower angles but lost 65 at the highest. Lower angles accounted for 29\% of the training assignments to B's largest turn. Under squared loss its center (0.743034\,rad) closely matched the group mean, falling 0.000763\,rad below the lower edge of the nominal band around 0.793797\,rad. Of 128 high-angle targets, 62 used this center, 61 used 0.711845\,rad and five used 0.632974\,rad.

The 50\,mrad band describes decoding error. We scored placement from simulated contacts and direction checks at both pin positions.

\end{document}